\def\MELTclean{1}
\documentclass[letterpaper, 10 pt, conference]{ieeeconf}
\IEEEoverridecommandlockouts
\usepackage{amsmath,amssymb,mathtools,bm}
\usepackage{graphicx,booktabs,multirow,tabularx}
\usepackage[dvipsnames,table]{xcolor}
\usepackage{cite}
\usepackage{tikz,pgfplots,xspace}
\usetikzlibrary{positioning,arrows.meta}
\pgfplotsset{compat=1.18}
\usepackage[hidelinks]{hyperref}
\hypersetup{pdftitle={MELT: Multiscale Point Tokens for Zero-Shot Sim-to-Real Pick-and-Place},pdfauthor={Wenjing Qiu, Wenqing Xu, Yufei Jin, Yidong Xu, Heng Tao Shen, Yunfan Ren},pdfsubject={Point-cloud reinforcement learning for manipulation}}

\definecolor{seedblue}{HTML}{1F567D}
\definecolor{seedorange}{HTML}{C47F17}
\definecolor{seedgreen}{HTML}{738273}

\newcommand{\revision}[1]{#1}
\newcommand{\startrevision}{}
\newcommand{\stoprevision}{}
\DeclareRobustCommand{\finaledit}[1]{#1}
\ifdefined\MELTclean
  \DeclareRobustCommand{\edited}[1]{#1}
\else
  \definecolor{WritingRed}{HTML}{C41220}
  \DeclareRobustCommand{\edited}[1]{\textcolor{WritingRed}{#1}}
\fi

\newcommand{\oursrow}{\rowcolor{black!5}}
\newcommand{\tabnote}[2]{\par\vspace{3pt}\begin{minipage}{#1}\footnotesize\raggedright #2\end{minipage}}
\makeatletter
\newcommand{\MELToverview}[1]{%
  \begingroup
  \@ifundefined{Gread@transgroupfalse}{}{\let\Gread@transgrouptrue\Gread@transgroupfalse}%
  \includegraphics[width=0.96\textwidth]{#1}%
  \endgroup}
\makeatother
\begin{document}
\bstctlcite{IEEEreferenceControl}
\title{\LARGE \bf MELT: Multiscale Point Tokens for Zero-Shot Sim-to-Real Pick-and-Place}
\author{Wenjing Qiu$^{1}$, Wenqing Xu$^{1}$, Yufei Jin$^{1,2}$, Yidong Xu$^{1}$, Heng Tao Shen$^{1}$, and Yunfan Ren$^{1,2,*}$\\[3pt]
{\normalsize $^{1}$\,Tongji University \qquad $^{2}$\,WorldMind}%
\thanks{$^{*}$Corresponding author: Yunfan Ren (\texttt{yunfan@tongji.edu.cn}).}%
}
\maketitle
\thispagestyle{empty}
\pagestyle{empty}

\begin{abstract}
    \edited{Grasping is fundamental to robotic manipulation.
    Evaluations often focus on grasp success rate, but productivity in continuous pick-and-place depends on the number of successful placements per minute.
    To sustain high throughput, the robot needs low-latency visual feedback to correct alignment errors before the gripper closes.
    Recent methods distill privileged teachers into visual policies for zero-shot grasping.
    However, the sim-to-real gap in throughput can vary substantially across visual representations, even when policies achieve nearly identical placement rates in simulation.}
    We introduce MELT (Multiscale Encoding into Local Tokens), a point-cloud encoder that \edited{represents each location at three fixed spatial scales in the robot's base frame.
    MELT learns to fuse the three scales into one token per center using local features and neighborhood occupancy.
    We train MELT and a recurrent controller entirely in simulation through online distillation followed by reinforcement learning.
    Each placement earns a reward, and successive picks share a fixed time budget.
    We evaluated six encoders on colored point clouds with the same teacher and controller architecture.
    MELT and PointPatch each placed about 28 objects per minute in simulation.}
    Without \edited{real-world demonstrations or} fine-tuning, both completed all 20 trials across five fixed object--placement pairs on a \mbox{PiPER-X} arm.
    \edited{MELT required 59.23\,s of active execution time, compared with 89.11\,s for PointPatch.
    MELT achieved the highest throughput among the six encoders, with 20.26 placements per active minute versus 13.47 for PointPatch, a 50.4\% increase.}
\end{abstract}
\vspace{5pt}
{\small\noindent
\textbf{Project page:}~\mbox{\url{https://orcabotics.github.io/melt/}}\par}

\section{Introduction}
\label{sec:intro}
\begin{figure}[!t]
\centering
\includegraphics[width=\columnwidth]{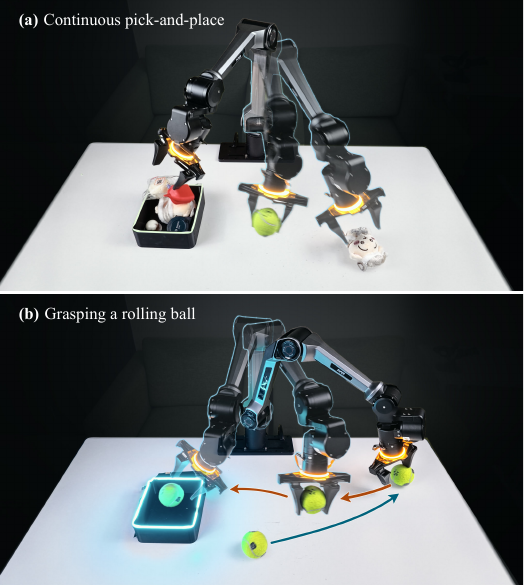}
\caption{Zero-shot pick-and-place with MELT. Each panel overlays frames from one real-world trial. (a)~The robot places successive objects in a bin. (b)~The gripper tracks and grasps the ball as it rolls back after contact.}
\label{fig:teaser}
\end{figure}

\edited{Reliable grasping is fundamental to automated sorting and packing.
In continuous pick-and-place (Fig.~\ref{fig:teaser}), success rate alone can hide the time spent recovering from a missed grasp.
A successful retry still delays the next pick.
Throughput captures this cost by counting successful placements per minute.
Approaching faster can increase throughput, but it also leaves less time to correct misalignment.
Waiting for another camera frame lengthens the cycle, while closing too early can push the object away.
Low-latency visual feedback helps the controller adjust the approach before contact.}

\edited{Parallel simulation allows robots to learn such corrections through large-scale reinforcement learning (RL)~\cite{makoviychuk2021isaacgym}.
Policies trained entirely in simulation can grasp unfamiliar objects on real robots~\cite{qin2023dexpoint}.
Distilling a privileged teacher into a visual policy also enables rapid, repeated grasping and transport~\cite{lum2025dextrahg}.
Yet similar success rates in simulation can mask large differences in success on hardware~\cite{marangola2026drift}.
The sim-to-real gap in throughput also depends on the visual representation.
Two policies can achieve nearly identical throughput in simulation and succeed on every physical trial, yet one may place far more objects per minute on the robot.}

\edited{Consider a gripper approaching the rim of a cup.
If a finger nudges the cup, differences in friction between simulation and hardware can change how far it slides~\cite{peng2018dynamics}.
To recover, the policy must locate the rim relative to the fingers.
A point-cloud patch with a fixed number of neighbors shrinks as sampling density increases.
A patch that includes the fingers in simulation may therefore cover only the rim on hardware.
How can we design a visual representation that supports fast closed-loop control and high throughput on hardware after zero-shot transfer?}

We introduce MELT (Multiscale Encoding into Local Tokens), a compact point-cloud encoder for zero-shot pick-and-place.
Our key idea is to \edited{keep the physical scales fixed across domains while learning how to combine them at each location.
MELT gathers points within 2, 5, and 10\,cm of each center in the robot's base frame.
A shared network scores each scale using local features, center coordinates, radius, and neighborhood occupancy.
MELT fuses the three features into one token before applying self-attention across centers.}
\edited{A recurrent} controller uses MELT features, frame age, and robot feedback to adjust the approach between camera updates.

During online distillation, the visual policy controls the simulated arm and queries a privileged RL teacher at the states it visits~\cite{ross2011dagger}.
\edited{We then use asymmetric proximal policy optimization (PPO) to refine the encoder and controller jointly.
Successive placements share a fixed time budget.}
Each successful placement earns a reward and immediately brings in the next object.
A brief correction that prevents a retry can thus leave time for an extra placement.

\edited{We compare six point-cloud encoders using the same teacher, controller architecture, and action space.
With colored point clouds, MELT and our PointPatch baseline~\cite{gyenes2025pointpatchrl} averaged 28.00 and 27.85 placements per simulated minute, respectively (Table~\ref{tab:main}).
Without real-world demonstrations or fine-tuning, both completed all 20 trials across five fixed object--placement pairs on a \mbox{PiPER-X} arm.
MELT achieved 20.26 placements per active minute versus 13.47 for PointPatch, a 50.4\% increase (Fig.~\ref{fig:real_times}c).
MELT completed each of the four five-object rounds faster than PointPatch.
Active time includes corrections and retries and excludes manual setup and resets.}

We make three contributions.\par\nopagebreak
\begin{itemize}
    \item \textbf{\edited{A multiscale point-cloud representation.}} \edited{MELT learns to fuse features from three scales into one token per center. With geometry alone, learned weights improved simulated throughput over uniform weights across three training seeds.}
    \item \textbf{\edited{High-throughput zero-shot transfer.}} \edited{We evaluated six encoders with and without color. In both settings, MELT completed all 20 physical trials and achieved the highest throughput on hardware.}
    \item \textbf{Training for sustained throughput.} We combine online distillation with reward-based refinement over successive picks. \edited{In geometry-only simulations, PPO increased mean throughput from 23.73 to 27.51 placements per minute.}
\end{itemize}

\section{Related Work}
\label{sec:related_work}
\subsection{\edited{Zero-Shot Transfer and Manipulation Throughput}}
\edited{DextrAH-G and Drift report both success and throughput on hardware~\cite{lum2025dextrahg,marangola2026drift}.}
Action horizons differ across systems, so inference latency alone cannot determine cycle time.
\edited{Throughput also accounts for time spent on corrections and failed attempts.}

Asymmetric actor--critic learning exploits privileged state information during training~\cite{pinto2018asymmetric}, while DAgger provides supervision at learner-visited states~\cite{ross2011dagger}.
\edited{DextrAH-G and DextrAH-RGB distill privileged RL teachers into visual policies~\cite{lum2025dextrahg,singh2024dextrahrgb}, while PartManip transfers skills to a student observing partial point clouds~\cite{geng2023partmanip}.
DemoStart initializes an RL curriculum with demonstrations~\cite{bauza2025demostart}, and ADEPT learns reusable dexterous priors through distillation and RL~\cite{lee2026adept}.}

Squint explores direct visual RL by accelerating soft actor--critic (SAC)~\cite{haarnoja2018sac} in parallel simulation~\cite{almuzairee2026squint}.
Drift~\cite{marangola2026drift} trains a controller with asymmetric PPO and a frozen visual encoder.
\edited{After imitation,} Xing et al.~\cite{xing2025bootstrapping} refine a flight policy with asymmetric RL, while DoorMan~\cite{xue2025doorman} applies group relative policy optimization to a distilled RGB policy.

Transfer strategies include randomizing appearance and dynamics~\cite{tobin2017domain,peng2018dynamics}, training in digital twins with demonstrations~\cite{torne2024rialto}, learning from human interventions~\cite{jiang2025transic}, and varying tool geometries procedurally~\cite{kedia2026simtoolreal}.
ManiVID-3D aligns viewpoints~\cite{li2026manivid}, while PALM aligns visual and proprioceptive features~\cite{wang2026palm}.

\edited{Action matching and feature alignment alone give no direct reward for completing more placements per minute.
Freezing the encoder also prevents task rewards from shaping its features.
After distillation, we use PPO~\cite{schulman2017ppo} to refine MELT and the recurrent controller jointly in simulation.
Successive placements share a time budget, so avoiding a retry leaves time to earn another reward.
With geometry alone, mean simulated throughput rose by 16.0\% after refinement (Fig.~\ref{fig:stage_vision}).}

\subsection{Point-Cloud Representations for Manipulation}
RVT aggregates rendered virtual views~\cite{goyal2023rvt}, while Act3D uses adaptive-resolution 3D feature fields for precise action prediction~\cite{gervet2023act3d}.
DP3 conditions Diffusion Policy~\cite{chi2023diffusionpolicy} on point clouds~\cite{ze2024dp3}. ClutterDexGrasp trains a DP3 student to grasp objects in clutter using a simulated RL teacher~\cite{chen2025clutterdexgrasp}.
OpenVLA and $\pi_{0.5}$ leverage large-scale pretraining to support robot adaptation~\cite{pi2025pi05,kim2025openvla}.

PointNet, PointNet++, PointMLP, and Point Transformer V3 provide pointwise, hierarchical, and attention-based architectures for geometric representation learning~\cite{qi2017pointnet,qi2017pointnetpp,ma2022pointmlp,wu2024ptv3}.
Self-supervised 3D representations support visual RL~\cite{ze2023selfsupervised3d}, and point-cloud observations can improve robustness to appearance variations~\cite{peri2024pointcloud}.
\edited{Ling et al.~\cite{ling2023efficacy} highlight the value of 3D representations for reasoning about robot--object spatial relationships.}
HACMan couples point-cloud observations with contact-location and motion decisions~\cite{zhou2023hacman}, while Fourier feature mappings improve high-precision point-cloud imitation learning~\cite{gyenes2026fourier}.

DexPoint augments observations with an imagined point cloud of the hand~\cite{qin2023dexpoint}.
PointPatchRL tokenizes local patches and studies masked reconstruction~\cite{gyenes2025pointpatchrl}.
\edited{Multiscale grouping in} PointNet++ concatenates features extracted at multiple radii~\cite{qi2017pointnetpp}.
For airborne point-cloud segmentation, Sevinc and Karas~\cite{sevinc2026msg} apply self-attention across scales before combining them with learned weights.

\begin{figure*}[t]
\centering
\MELToverview{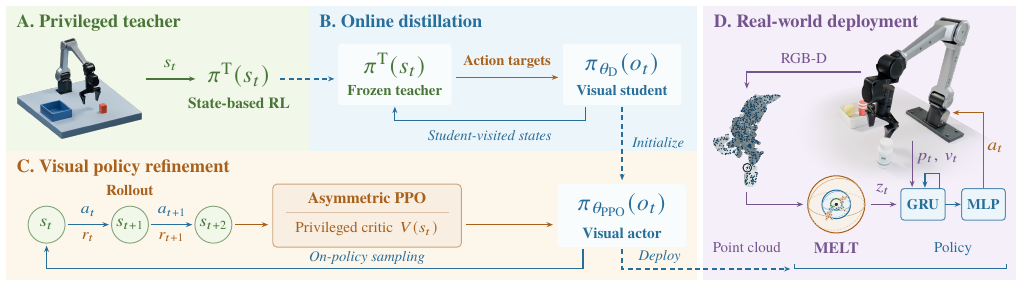}
\caption{Simulation learning and fixed-weight deployment. (A) A privileged-state teacher learns the task. (B) The frozen teacher supervises the visual student at student-visited states, yielding parameters $\theta_{\mathrm D}$. (C) On-policy PPO refines the same visual policy to $\theta_{\mathrm{PPO}}$ using task rewards and a privileged critic. Blue dashed arrows transfer weights. (D) MELT (Fig.~\ref{fig:multiscale-encoder}) encodes point clouds, while robot feedback $p_t$ and visual metadata $v_t$ enter the recurrent policy to produce commands $a_t$. Deployment fixes the learned weights. The PiPER-X rendering depicts the scene recorded by the RGB-D camera that supplied the point cloud.}
\label{fig:overview}\label{fig:pointcloud-observation}
\end{figure*}

\edited{Our PointPatch baseline uses 16 neighbors per patch, so the patch radius varies with sampling density.
Concatenation widens the descriptor with each added scale, while cross-scale attention requires a separate attention operation at every center.
MELT uses the same three radii in both domains and learns scale weights from local features and neighborhood occupancy.
At a candidate grasp point, the 2\,cm neighborhood can capture the local surface shape, while the 10\,cm neighborhood can also include the approaching fingertips.
Fusing the three scales at each of 32 centers reduces 96 neighborhood descriptors to 32 fixed-width tokens before self-attention (Fig.~\ref{fig:multiscale-encoder}).
We compared six point-cloud encoders using the same teacher and controller architecture. MELT achieved the highest throughput after zero-shot transfer with both input modalities (Table~\ref{tab:main}, \mbox{Fig.~\ref{fig:real_times}b--c}).}

\section{Learning and Deployment System}
\label{sec:method}
\subsection{Task Formulation}
We consider continuous pick-and-place, in which a robot repeatedly grasps objects and places them in a designated receptacle. Our goal is to learn a visuomotor policy that performs this task quickly and reliably across variations in object geometry, pose, and physical properties.

We formulate the task as a partially observable Markov decision process (POMDP). A single fixed RGB-D camera provides only a partial view of the scene. The gripper can occlude the object, and visual observations may lag behind the robot's motion. At each control step $t$, the policy selects an action according to
\begin{equation}
\label{eq:policy}
a_t \sim \pi_\theta(\cdot \mid o_t,h_{t-1}),
\end{equation}
where $o_t$ is the current observation, $h_{t-1}$ summarizes the observation history, and $a_t$ controls the arm and gripper. We train the policy entirely in simulation and deploy it on a physical \mbox{PiPER-X} arm with fixed weights (Fig.~\ref{fig:overview}).

\subsection{Teacher--Student Reinforcement Learning}
\subsubsection{Privileged Teacher}
To separate control from perception, we first train a state-based teacher using proximal policy optimization (PPO)~\cite{schulman2017ppo}. The teacher observes the object's ground-truth pose, linear velocity, and grasp geometry. Its critic also observes physical properties such as mass and friction. A performance-based curriculum progresses from reaching to grasping and placement under increasingly varied physical conditions.

\subsubsection{Online Distillation}
Small action errors can lead a visual policy into states that the teacher rarely encounters. We therefore let the recurrent student control the robot in simulation and query the frozen teacher at the states the student visits~\cite{ross2011dagger}. We match the two policies by minimizing
\begin{equation}
\label{eq:distill}
\thinmuskip=2mu\relax
\medmuskip=3mu\relax
\thickmuskip=3mu\relax
\mathcal L_{\mathrm{distill}}=
\mathbb E_{\pi_\theta}\!\Bigl[
\tfrac{1}{7}\bigl\|
\tanh\mu_\theta(o_t,h_{t-1})-\tanh\mu_T(s_t^T)
\bigr\|_2^2\Bigr],
\end{equation}
where the expectation is over student rollouts, $s_t^T$ is the teacher's privileged observation, and $\mu_\theta$ and $\mu_T$ are the student and teacher action means before the $\tanh$ transformation.

\subsubsection{Asymmetric Reinforcement Learning}
Matching individual actions does not directly optimize placement success. After distillation, we use task rewards to jointly optimize the visual encoder and recurrent policy with asymmetric PPO. We initialize the critic from the teacher's value network and briefly train it with the actor frozen. We then update both networks without the imitation loss. Only the critic has access to privileged state information.

\subsubsection{Reward Design}
The teacher and visual student share two core reward terms. For each object, the event term adds $w_g=40$ on the first valid grasp and $w_p=250$ on successful placement. The progress reward during transport is
\begin{equation}
\label{eq:reward}
r_t^{\mathrm{prog}} = w_d\, g_{t-1}g_t\,\operatorname{clip}(d_{t-1}-d_t,-\delta,\delta),
\end{equation}
where $d_t$ is the distance from the object to the placement target and $g_t$ indicates a valid grasp. This term rewards a decrease in distance only while the grasp is maintained ($g_{t-1}=g_t=1$). We use $w_d=40$ and $\delta=0.05$\,m. All reward terms are scaled by the control interval $\Delta t=0.02$\,s.

After each successful placement, a new object appears in the same episode. The fixed time budget and discounted return thus encourage earlier completion without an explicit time penalty. Additional terms guide reaching and lifting and discourage abrupt motion. During PPO training of the visual policy, we also penalize occlusion of the target and disturbance of the object before a secure grasp.

\subsection{Visual and Proprioceptive Observations}
At each control step, the visual policy receives \mbox{$o_t=(P_t,m_t,p_t,v_t)$}, where $P_t$ is the point cloud, $m_t$ its point validity mask, $p_t\in\mathbb R^{36}$ the robot feedback, and $v_t\in\mathbb R^3$ the timing and validity information for the visual frame.

\subsubsection{Point-Cloud Representation}
We back-project depth measurements into 3D and transform the points into the robot base frame, providing a common spatial reference in simulation and on hardware. After cropping to the workspace, we sample $N=512$ points with replacement. Each point carries its Cartesian coordinates and registered RGB values. For geometry-only policies, we set the color channels to zero. The policy receives no target segmentation mask. During training, we randomize the camera pose, depth noise, and observation delay.

\subsubsection{Proprioceptive and Temporal Feedback}
Robot feedback includes joint positions and velocities, the end-effector pose, the gripper state, contact signals, and the previous action. The camera operates at 30\,Hz and the controller at 50\,Hz, so consecutive control steps may use the same frame. The vector $v_t$ records frame age and two flags indicating freshness and validity.

\begin{figure*}[t]
\centering
\includegraphics[width=0.96\textwidth]{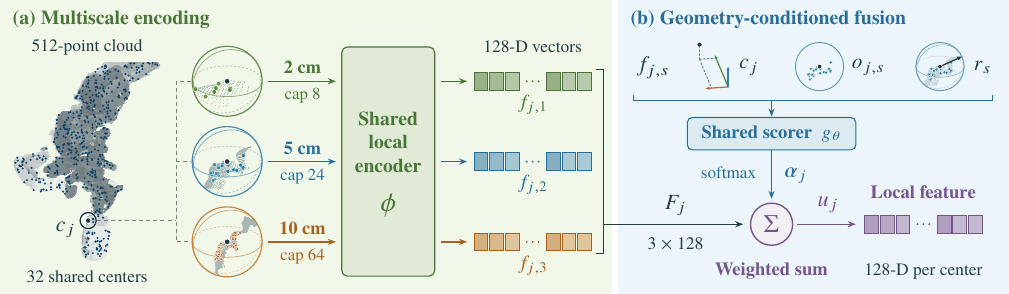}
\caption{Geometry-conditioned multiscale aggregation. (a) Neighborhoods of 2/5/10\,cm share each of 32 FPS centers, with caps of 8/24/64 points. Shared local encoding and per-scale pooling produce three 128-D features, collected as the rows of $F_j$. (b) A shared scorer uses each feature, center, radius, and occupancy. Softmax weights $\boldsymbol{\alpha}_j$ yield the weighted sum $u_j$ in~\eqref{eq:fusion} before center embedding and global encoding. Neighborhoods are independently magnified from a recorded 512-point input; gray points show depth context. Vector entries are abbreviated from an offline MELT forward pass on this frame.}
\label{fig:multiscale-encoder}
\end{figure*}
\subsection{Multiscale Encoding into Local Tokens (MELT)}
\label{sec:representation}
Grasping requires local surface detail near the fingertips as well as broader context about the object's position relative to the gripper. A neighborhood small enough to resolve an object's rim, for example, may exclude the approaching fingers. MELT therefore learns how to combine features from multiple neighborhoods at each spatial center before applying self-attention (Fig.~\ref{fig:multiscale-encoder}).

\subsubsection{Shared-Center Multiscale Neighborhoods}
We omit the time index for clarity. Given $P=\{(x_i,b_i)\}_{i=1}^{N}$, where $x_i\in\mathbb R^3$ is a point's position and $b_i\in\mathbb R^3$ is its color or a zero vector, we select $M=32$ centers by farthest-point sampling (FPS) over valid points. For each center $c_j$, let $\mathcal K_j(K_s)$ contain the indices of the $K_s$ nearest points. The neighborhood at scale $s$ is
\begin{equation}
\label{eq:neighborhood}
\mathcal N_{j,s}=
\{i\in\mathcal K_j(K_s)\mid
\|x_i-c_j\|_2\le r_s,\ m_i=1\}.
\end{equation}
For $S=3$ scales, we use radii $r_s$ of 2, 5, and 10\,cm and corresponding capacities $K_s$ of 8, 24, and 64 points.

\subsubsection{Local Feature Encoding}
A multilayer perceptron $\phi$ shared across scales encodes each point relative to its center. Channel-wise max pooling yields a local descriptor $f_{j,s}\in\mathbb R^{128}$. We also compute the occupancy $o_{j,s}$, the fraction of the neighborhood capacity filled by valid points.
\begin{equation}
\label{eq:local}
f_{j,s}=\max_{i\in\mathcal N_{j,s}}\phi([x_i-c_j,b_i]),\qquad
o_{j,s}=\frac{|\mathcal N_{j,s}|}{K_s}.
\end{equation}
\edited{If only three of the eight nearest samples are valid and within 2\,cm of $c_j$, the finest scale pools those three without expanding its radius.
A fourth valid sample within that radius raises occupancy from $3/8$ to $4/8$ even if every channel maximum stays unchanged.}

\subsubsection{Geometry-Conditioned Scale Fusion}
For each scale $s$, the shared scorer computes $\ell_{j,s}=g_\theta([f_{j,s},c_j,o_{j,s},r_s])$ at center $c_j$. Given the score vector $\boldsymbol{\ell}_j$ across scales, we compute the weights and fused descriptor as
\begin{equation}
\label{eq:fusion}
\boldsymbol{\alpha}_j=\operatorname{softmax}(\boldsymbol{\ell}_j),\qquad
u_j=\sum_{s=1}^{S}\alpha_{j,s}f_{j,s}.
\end{equation}
The token with positional encoding is $e_j=u_j+W_c c_j+b_c$. The weights $\alpha_{j,s}$ depend on the observed neighborhood at each center, so different parts of the same scene can emphasize different scales. Fusing the three scales before self-attention keeps the sequence at 32 tokens, one per center. A two-layer Transformer processes these tokens. We concatenate their masked mean and maximum and linearly project the result to a 256-dimensional visual feature $z_t$.

\subsection{Recurrent Control and Zero-Shot Deployment}
\label{sec:zero_shot}
\subsubsection{Recurrent Visuomotor Control}
To capture changes in the relative positions of the gripper and object, we use a gated recurrent unit (GRU) to integrate the MELT feature $z_t$ with robot feedback $p_t$ and visual metadata $v_t$ over time. Between camera updates, the GRU updates its hidden state using the latest robot feedback and the age of the available frame. The hidden state persists across successive placements within an episode.

The policy outputs a seven-dimensional action. Six components increment the previous joint position targets, and the seventh sets the absolute gripper opening.

\subsubsection{Zero-Shot Deployment}
We deploy the policy on a \mbox{PiPER-X} arm with a single fixed RealSense D455 camera. Camera calibration aligns the measured point cloud with the robot base frame used in simulation. The controller runs at 50\,Hz with the learned weights held fixed. We use no real-world demonstrations or fine-tuning.

\section{Experiments}
\label{sec:experiments}
\revision{We investigate three questions. (RQ1) How reliably and efficiently does MELT transfer from simulation to real-world pick-and-place? (RQ2) How do visual representations and input modalities affect manipulation performance and sim-to-real transfer? (RQ3) How do multiscale fusion, reinforcement learning, and visual feedback contribute to policy performance?}

\startrevision
\subsection{Experimental Setup}
\label{sec:eval_setup}
\subsubsection{Simulation and Training}
We use MuJoCo Warp to simulate a six-DoF \mbox{PiPER-X} arm with a parallel gripper. The visual student trains on four families of procedurally generated objects (boxes, cylinders, stepped blocks, and L-shaped objects). One target at a time appears at rest with a randomized pose and geometry. We also vary physical properties, actuator dynamics, and sensing conditions.

We train the privileged teacher in 8,192 parallel environments. The student undergoes 3,000 online distillation iterations followed by 1,600 PPO iterations, with 512 environments and 32 control steps per rollout. We truncate backpropagation every 16 steps during distillation. The visual feature and GRU hidden state each have 256 dimensions. On hardware, both contact channels use the same calibrated gripper-effort signal.

\subsubsection{Baselines and Comparisons}
\finaledit{We compare complete manipulation systems and evaluate point-cloud encoders within a shared learning framework.}

DP3~\cite{ze2024dp3} learns from 1,000 successful simulated demonstrations generated by our privileged teacher and transfers to hardware without real-world fine-tuning. Both adaptations of $\pi_{0.5}$~\cite{pi2025pi05} start from a common checkpoint adapted on 420 simulated trajectories. The simulation branch uses 484 trajectories in total. The hardware branch undergoes two further stages of adaptation on autonomous real-robot demonstrations, with seven training episodes in the final stage.

The shared Squint~\cite{almuzairee2026squint} and ResNet-18~\cite{he2016resnet} baselines follow our distillation--PPO pipeline. We evaluate Squint with and without enhanced appearance domain randomization (DR) and ResNet-18 with RGB and RGB-D inputs. We evaluate the standalone SAC~\cite{haarnoja2018sac} variant of Squint~\cite{almuzairee2026squint} only in simulation.

We compare MELT with PointPatch~\cite{gyenes2025pointpatchrl}, PointNet~\cite{qi2017pointnet}, PointNet++~\cite{qi2017pointnetpp}, PointMLP~\cite{ma2022pointmlp}, and PTv3 with layer normalization~\cite{wu2024ptv3} using both XYZ and XYZ+RGB inputs. These comparisons share the teacher, task, controller, action space, and standard training budget. Our PointPatch adaptation encodes the 16 nearest neighbors of each of 32 centers.

\begin{table}[t]
\centering\footnotesize\setlength{\tabcolsep}{3pt}\renewcommand{\arraystretch}{1.12}
\caption{Task performance in simulation and on the robot. Both throughputs count placements per minute per arm.}\label{tab:s1_systems}\label{tab:real_systems}
\begin{tabularx}{\columnwidth}{@{}>{\raggedright\arraybackslash}Xrrrr@{}}\toprule
 & \multicolumn{2}{c}{Simulation} & \multicolumn{2}{c}{Real robot} \\
\cmidrule(lr){2-3}\cmidrule(l){4-5}
Policy & SR@4s (\%) & $Q_{\rm sim}$ & Success & $Q_{\rm real}$ \\\midrule
\oursrow MELT (XYZ+RGB) & $97.09\pm0.28$ & $28.00\pm1.14$ & \textbf{20/20} & \textbf{20.26} \\
$\pi_{0.5}$ (adapted) & $76.75$ & $9.79$ & 12/20 & 3.99 \\
DP3 & $78.68\pm1.92$ & $9.97\pm0.69$ & 9/20 & 3.59 \\
\midrule
Squint (SAC) & $29.57\pm1.60$ & $1.11\pm0.08$ & --- & --- \\
Squint (shared) & $97.42\pm0.32$ & $29.02\pm0.53$ & 0/20 & 0 \\
Squint (shared + DR) & $95.50\pm0.33$ & $23.84\pm0.91$ & 0/20$^\dagger$ & 0 \\
ResNet-18 (RGB) & $\mathbf{97.68}\pm0.36$ & $\mathbf{29.64}\pm0.92$ & 0/20$^\dagger$ & 0 \\
ResNet-18 (RGB-D) & $97.30\pm0.41$ & $29.28\pm0.93$ & 0/20$^\dagger$ & 0 \\
\bottomrule\end{tabularx}
\tabnote{\columnwidth}{$^\dagger$Operator-reported outcomes. Complete per-attempt timestamps are unavailable.}
\end{table}

\begin{figure*}[t]
\centering\includegraphics[width=\textwidth]{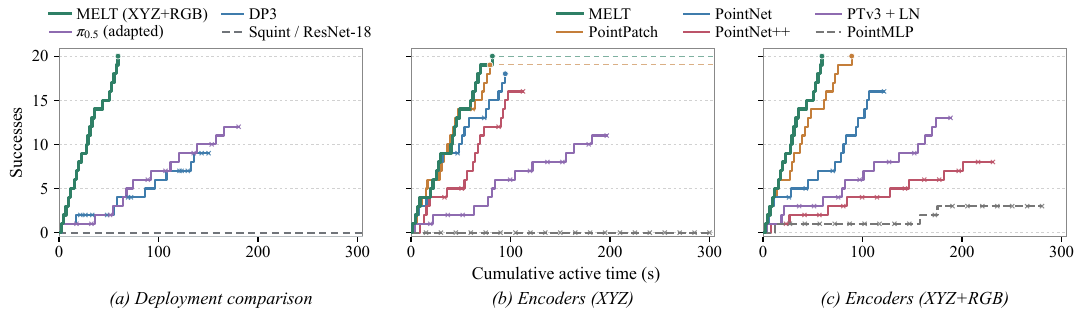}
\caption{Cumulative successful placements over 20 physical trials. (a) Deployed systems. (b, c) Point-cloud encoders trained under the same pipeline. \finaledit{The gray dashed line in (a) is a zero-success reference for both shared-pipeline Squint variants and both ResNet-18 variants (0/20 each).} Each recorded trajectory spans four rounds in P01--P05 order. Crosses indicate failures and timeouts. Manual resets are excluded.}
\label{fig:real_times}
\end{figure*}

\subsubsection{Evaluation Protocols}
In simulation, we evaluate each policy in 256 parallel environments for 48\,s each, with a 40\,s episode limit. A successful placement requires a stable bilateral grasp, a lift above the table, and release inside the receptacle. We average three evaluation runs per training seed and report the mean and sample standard deviation across three training seeds. Adapted $\pi_{0.5}$ uses a single training seed.

For each physical configuration, we report four recorded rounds using a single checkpoint. In each round, the operator presents five objects at marked positions in a fixed order (P01--P05), yielding 20 attempts per configuration. The objects are a white box, a bread-shaped object, a tennis ball, a medicine bottle, and a snack cup. The recurrent state persists between placements within a round. Each attempt ends upon successful placement, an operator-identified failure, or a 15\,s timeout.

\begin{table*}[t]
\centering\small\setlength{\tabcolsep}{4.5pt}\renewcommand{\arraystretch}{1.10}
\caption{Point-cloud encoder comparisons in simulation and on the real robot.}
\label{tab:main}\label{tab:color_pairs}\label{tab:real}
\begin{tabularx}{\textwidth}{@{}Xrrrr@{\hspace{13pt}}rrrr@{}}\toprule
 & \multicolumn{4}{c}{XYZ} & \multicolumn{4}{c}{XYZ+RGB} \\
\cmidrule(r){2-5}\cmidrule(l){6-9}
 & \multicolumn{2}{c}{Simulation} & \multicolumn{2}{c}{Real robot} & \multicolumn{2}{c}{Simulation} & \multicolumn{2}{c}{Real robot} \\
\cmidrule(r){2-3}\cmidrule(lr){4-5}\cmidrule(lr){6-7}\cmidrule(l){8-9}
Encoder & SR@4s (\%) & $Q_{\rm sim}$ & Success & \edited{$Q_{\rm real}$} & SR@4s (\%) & $Q_{\rm sim}$ & Success & \edited{$Q_{\rm real}$} \\\midrule
\oursrow MELT (ours) & $\mathbf{97.15}\pm0.35$ & $\mathbf{27.75}\pm0.59$ & \textbf{20/20} & \edited{\textbf{14.68}} & $\mathbf{97.09}\pm0.28$ & $\mathbf{28.00}\pm1.14$ & \textbf{20/20} & \edited{\textbf{20.26}} \\
PointPatch~\cite{gyenes2025pointpatchrl} & $96.59\pm0.40$ & $26.61\pm1.35$ & 19/20 & \edited{14.37} & $96.91\pm0.27$ & $27.85\pm0.68$ & \textbf{20/20} & \edited{13.47} \\
PointNet~\cite{qi2017pointnet} & $96.32\pm0.01$ & $25.69\pm0.39$ & 18/20 & \edited{11.40} & $96.72\pm0.26$ & $26.93\pm0.88$ & 16/20 & \edited{7.89} \\
PointNet++ (SSG)~\cite{qi2017pointnetpp} & $93.58\pm2.81$ & $19.77\pm4.41$ & 16/20 & \edited{8.53} & $93.68\pm1.56$ & $20.57\pm3.29$ & 8/20 & \edited{2.08} \\
PTv3 + LN~\cite{wu2024ptv3} & $85.33\pm8.14$ & $14.84\pm5.56$ & 11/20 & \edited{3.36} & $91.96\pm2.02$ & $18.52\pm2.68$ & 13/20 & \edited{4.14} \\
PointMLP~\cite{ma2022pointmlp} & $31.20\pm54.04$ & $7.31\pm12.65$ & 0/20 & \edited{0.00} & $79.17\pm25.24$ & $16.42\pm10.52$ & 3/20 & \edited{0.64} \\
\bottomrule\end{tabularx}
\tabnote{\textwidth}{\edited{$Q_{\rm sim}$ and $Q_{\rm real}$ count placements per minute per arm. We compute $Q_{\rm real}$ from the cumulative active times in Fig.~\ref{fig:real_times}b--c. Success counts placements within 15\,s.} \revision{For one PointMLP seed, the XYZ and XYZ+RGB runs differed in training history.}}
\end{table*}

\subsubsection{Evaluation Metrics}\label{sec:metrics}
In simulation, SR@4s is the percentage of scored instances placed within 4\,s. The denominator includes all completed placements and unsuccessful instances terminated after 4\,s. It excludes unsuccessful instances terminated at or before 4\,s and all instances still active at the evaluation cutoff, even if overdue. The timer resets only after a successful placement or an episode reset.
\edited{For example, a successful retry 5\,s after the object appears counts toward throughput but misses the SR@4s deadline.}

We report throughput as $Q=60N_{\mathrm{placed}}/T$ placements per minute per arm, where $N_{\mathrm{placed}}$ counts all successful placements and $T$ is measured in seconds. For $Q_{\mathrm{sim}}$, $T=T_{\mathrm{sim}}$ is the total simulation time across environments, including failures and idle periods. For $Q_{\mathrm{real}}$, $T=T_{\mathrm{active}}$ is the total physical execution time, including failures and timeouts but excluding manual setup and reset pauses.

\edited{For each encoder and input modality, we pool placements and active time across all four rounds of a single deployed checkpoint before computing $Q_{\mathrm{real}}$.}
\par\stoprevision

\startrevision
\subsection{Overall Performance (RQ1)}
\label{sec:s1_results}\label{sec:system_results}
\finaledit{MELT (XYZ+RGB) achieves competitive success rates and throughput in simulation (Table~\ref{tab:s1_systems}). Without real-world demonstrations or fine-tuning, it completes all 20 reported physical trials in 59.23\,s of active time, or 20.26 placements per active minute. It outperforms both DP3 and adapted $\pi_{0.5}$ in physical success rate and throughput (Fig.~\ref{fig:real_times}a).}

\finaledit{ResNet-18 (RGB) achieves the highest mean SR@4s and throughput in simulation. On the physical robot, both ResNet-18 variants and both shared-pipeline Squint policies record zero successful placements (Table~\ref{tab:s1_systems}).}
\par\stoprevision

\startrevision
\subsection{Visual Representation and Input Modality (RQ2)}
\label{sec:representation_results}
\subsubsection{Point-Cloud Encoders}
\edited{MELT achieves the highest physical throughput with both input modalities (Table~\ref{tab:main}).} With XYZ input, MELT improves upon PointPatch by 0.56 percentage points in SR@4s and 1.14 placements per simulated minute per arm. Both gains hold across all three paired training seeds.

\edited{With XYZ+RGB input, MELT leads PointPatch by just 0.15 placements per minute in simulation.
Both complete all 20 physical trials, but the gap widens to 6.79 placements per active minute (20.26 versus 13.47).}
\finaledit{MELT requires 59.23\,s of active execution time compared with 89.11\,s for PointPatch, a 33.5\% reduction (Fig.~\ref{fig:real_times}c).}
\edited{At equal placement counts, this translates to 50.4\% higher throughput.
MELT finishes each round faster, although PointPatch takes less time on average for the first object (P01).}
The largest time savings occur for the snack cup and the bread-shaped object.

\subsubsection{Effect of RGB Input}
Adding RGB raises mean simulated throughput across the baselines in Table~\ref{tab:main}, while its physical effect varies across architectures. MELT achieves comparable simulation performance with and without color. Its geometry-only policy completes all 20 reported physical trials. The XYZ+RGB policy takes 27.5\% less active time overall. The largest difference occurs for the snack cup, with mean times of 11.00\,s for XYZ and 4.28\,s for XYZ+RGB.
\edited{For PointPatch, adding color increases the number of successful trials from 19 to 20 but reduces throughput from 14.37 to 13.47 placements per active minute.}

\subsubsection{Robustness to Appearance Shifts}
We vary lighting, shadows, textures, and colors in paired evaluations of frozen policies while keeping task physics and the depth noise model fixed. For MELT and PointPatch, SR@4s changes by at most 0.45 percentage points. Enhanced appearance DR reduces the drop for shared Squint from 32.23 to 1.02 percentage points. Both ResNet-18 variants retain at least 97\% SR@4s. Their physical results suggest that sensitivity to the tested appearance shifts alone cannot explain the transfer gap.
\par\stoprevision

\startrevision
\subsection{Ablation Studies and Policy Analysis (RQ3)}
\label{sec:ablation_results}
\begin{table}[!htb]
\centering\small\setlength{\tabcolsep}{3pt}\renewcommand{\arraystretch}{1.12}
\caption{Scale and fusion ablations in simulation (XYZ).}\label{tab:sim_ablation}
\begin{tabularx}{\columnwidth}{@{}Xrr@{}}\toprule
Variant & SR@4s (\%) & $Q_{\rm sim}$ \\\midrule
\oursrow MELT: learned multiscale fusion & $\mathbf{97.15}\pm0.35$ & $\mathbf{27.75}\pm0.59$ \\
Single-scale patch (2\,cm) & $96.53\pm0.50$ & $27.09\pm0.70$ \\
Multiscale uniform fusion & $96.85\pm0.48$ & $26.67\pm1.86$ \\
\bottomrule\end{tabularx}
\end{table}

\subsubsection{Multiscale Representation and Adaptive Fusion}
In simulation, uniform fusion assigns equal weights to the three scales. It yields higher SR@4s but lower throughput than the single-scale variant using a 2\,cm neighborhood capped at eight points (Table~\ref{tab:sim_ablation}). Geometry-conditioned fusion achieves the highest mean performance on both metrics, exceeding uniform fusion by 0.30 percentage points in SR@4s and 1.08 placements per minute per arm. Both gains hold across all three paired training seeds.

\begin{figure}[!htb]
\centering
\includegraphics[width=\columnwidth]{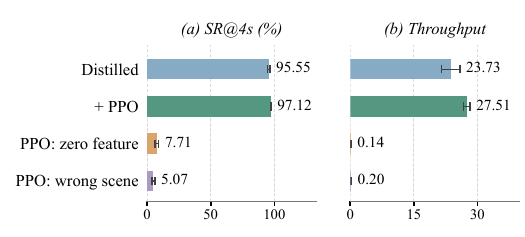}
\caption{\revision{Policy refinement and visual dependence of MELT (XYZ). All four conditions were evaluated in a separate simulation batch using the same training and evaluation seeds as in Table~\ref{tab:sim_ablation}. Bars show means with sample standard deviations across three training seeds. Throughput is measured in placements per simulated minute per arm.}}
\label{fig:stage_vision}
\end{figure}

\subsubsection{Contribution of Reinforcement Learning}\label{sec:stage_vision}
Online distillation alone achieves an SR@4s of 95.55\%. Subsequent PPO optimization improves both metrics across all three paired training seeds, increasing mean throughput from 23.73 to 27.51 placements per minute per arm (Fig.~\ref{fig:stage_vision}). This gain highlights the contribution of task rewards to execution efficiency beyond teacher supervision.

\subsubsection{Dependence on Visual Feedback}
We either zero the encoder output or replace the point cloud and its visual metadata with those from another environment while retaining the robot's own proprioceptive feedback. Both interventions reduce throughput by over 99\%, indicating that the policy relies on visual observations matched to the current scene.
\par\stoprevision

\startrevision
\subsection{Computational Efficiency}
\label{sec:deployment_compute}
\begin{table}[!htb]
\centering\small\setlength{\tabcolsep}{3pt}\renewcommand{\arraystretch}{1.12}
\caption{Policy size and full prediction latency (RTX 5090, batch 1).}
\label{tab:deployment_compute}
\begin{tabularx}{\columnwidth}{@{}>{\raggedright\arraybackslash}Xrrr@{}}\toprule
Policy & Parameters & p50 (ms) & p95 (ms) \\\midrule
$\pi_{0.5}$ (adapted) & 3.353\,B & \revision{51.07} & \revision{51.47} \\
DP3 & 255.149\,M & \revision{39.60} & \revision{40.10} \\
ResNet-18 (RGB)$^\ast$ & 12.488\,M & \revision{3.02} & \revision{3.04} \\
ResNet-18 (RGB-D)$^\ast$ & 12.491\,M & \revision{3.03} & \revision{3.06} \\
\oursrow MELT (XYZ+RGB) & 0.939\,M & \revision{2.46} & \revision{2.67} \\
\bottomrule\end{tabularx}
\tabnote{\columnwidth}{\revision{$^\ast$ResNet-18 timings use initialized weights and recorded inputs. All other timings use trained weights. Each prediction produces four actions for DP3, ten for adapted $\pi_{0.5}$, and one for the other policies. Parameter counts include frozen actor weights.}}
\end{table}

The complete MELT policy (XYZ+RGB) contains 0.939 million parameters, including 0.349 million in the visual encoder. Its 95th-percentile prediction latency is 2.67\,ms on an RTX 5090 (Table~\ref{tab:deployment_compute}). At batch size one, we time 1,000 synchronized predictions after 100 warm-up iterations. Timing covers the full prediction, including denoising where applicable, and excludes sensing, preprocessing, and data transfer.
\edited{At 50\,Hz, the controller issues a command every 20\,ms. MELT's 95th-percentile prediction time on the RTX 5090 accounts for 13.4\% of that interval.}

Across three seeds on RTX 6000D GPUs, student training costs 24.97 GPU-hours for MELT, 63.05 for ResNet-18 RGB, and 87.79 for ResNet-18 RGB-D, excluding the shared teacher. In a separate 6.5\,s deployment test on an RTX 5080, MELT averages 0.78\,ms per forward pass with FP32 CUDA Graph replay. The controller runs at 50\,Hz with asynchronous 30\,Hz visual observations.
\par\stoprevision

\startrevision
\subsection{Continuous and Dynamic Manipulation}
\label{sec:capabilities}
We further demonstrate continuous pick-and-place across objects of diverse shapes, sizes, and materials (Fig.~\ref{fig:teaser}a).
MELT completes 29 placements in 57.5\,s across four continuous manipulation sequences with two receptacle sizes, achieving an aggregate throughput of 30.3 placements per minute, with individual sequences ranging from 27.8 to 35.0.

Despite being trained with initially stationary objects, MELT exhibits emergent reactive manipulation capabilities without specialized training for moving targets.
The policy successfully grasps rolling oranges, tennis balls, and a hopping wind-up toy.
We also observe a non-prehensile interaction before grasping.
Near the table edge, contact with the gripper redirects a rolling ball inward, after which the policy follows and successfully grasps it (Fig.~\ref{fig:teaser}b).
These demonstrations are excluded from the benchmark statistics.
\par\stoprevision

\section{Conclusion}
\label{sec:conclusion}
\edited{We introduced MELT, a point-cloud encoder for high-throughput pick-and-place.
MELT uses the same three neighborhood radii in simulation and on hardware.
At each center, it weights the three scales using local features and neighborhood occupancy.
The resulting token captures fine surface detail and the object's position relative to the gripper.
We trained the encoder and recurrent controller entirely in simulation through online distillation followed by PPO.
In geometry-only simulations, learned fusion yielded higher throughput than uniform weighting, and PPO improved on distillation alone across all three seeds.}

\edited{With colored point clouds, MELT and PointPatch both averaged about 28 placements per minute in simulation.
After zero-shot transfer to a \mbox{PiPER-X} arm, both completed all 20 trials.
MELT placed 20.26 objects per active minute compared with 13.47 for PointPatch, a 50.4\% increase in throughput.
Among the six encoders, MELT achieved the highest throughput on hardware with both colored point clouds and geometry alone.}

\edited{Success rate gives equal credit to placements completed on the first attempt and those requiring several retries.
Throughput captures the time those retries cost.
Our hardware benchmark covered five fixed object--placement pairs.
Whether this advantage extends to cluttered scenes where grasping one object can disturb others remains open.}

\bibliographystyle{IEEEtran}
\bibliography{references}
\end{document}